\documentclass[11pt]{article}
\usepackage[hyperref]{ccl2025-en}
\usepackage{times}
\usepackage{url}
\usepackage{latexsym}
\usepackage{booktabs}
\usepackage{amsmath}
\usepackage{amssymb}
\usepackage{graphicx}
\usepackage{wrapfig}
\usepackage{listings}
\usepackage[most]{tcolorbox}
\usepackage{fancyhdr}

\newtcblisting{promptbox}[2][]{
  enhanced,
  breakable,
  listing only,
  colback=gray!3,
  colframe=black!45,
  colbacktitle=gray!15,
  coltitle=black,
  title={#2},
  fonttitle=\bfseries,
  arc=1mm,
  outer arc=1mm,
  boxrule=0.5pt,
  left=1mm,
  right=1mm,
  top=1mm,
  bottom=1mm,
  listing options={
    basicstyle=\ttfamily\scriptsize,
    breaklines=true,
    columns=fullflexible,
    keepspaces=true,
    showstringspaces=false
  },
  #1
}
\newcommand{\framework}{\textsc{Safer-IE}}

\title{\framework{} at CCL2026-MGBIE: Schema-Constrained Candidate Arbitration and Entity-Closed Relation Fusion}

\author{
Chenhao Hu,
Shi Ho Yin,
Jie Wei,
ZhiXian Xiao,
Ruifeng Xu,
Zhiling Zhou\thanks{\hspace{0.6em}Corresponding author.}
\\
Harbin Institute of Technology, Shenzhen, China
\\
\texttt{xingzhehu80@gmail.com, zzl3230136428@gmail.com}
}

\date{}

\begin{document}
\maketitle
\begin{abstract}
Training-free domain information extraction exhibits a structural precision--recall dilemma: diversified prompting improves candidate coverage but amplifies span drift, type conflicts, and unsupported relations. We present \framework{} (\textbf{S}chema-\textbf{A}ware \textbf{F}usion and \textbf{E}vidence-grounded \textbf{R}evision for Information Extraction), our system for the CCL2026-MGBIE no-finetuning track. \framework{} constructs retrieval-conditioned proposal views, separates a precision backbone from a recall-oriented union, and restricts an LLM arbiter to \texttt{keep}, \texttt{drop}, or schema-valid local \texttt{fix} actions. After a full-graph audit, the entity set is frozen and relations are monotonically pruned. Final fusion treats the pruned graph as a precision core and recovers an edge from the full-audit and strict-consensus graphs only when global agreement, schema checks, independent arbitration, and endpoint closure all hold. On the official test set, \framework{} obtains 0.4967 overall, including 0.7358 NER and 0.3373 RE, improving the organizer baseline by 4.87 absolute points.

\end{abstract}

\cclfootnote{
    \hspace{-0.65cm}
    \textcopyright 2026 China National Conference on Computational Linguistics

    \noindent Published under Creative Commons Attribution 4.0 International License
}

\section{Introduction}

The CCL2026-MGBIE task requires exact spans for 12 entity types and directed edges for 6 relation types in grain-breeding literature. Cultivar codes, gene and marker identifiers, long trait phrases, abbreviations, and coordination make entity boundaries brittle, a persistent problem in domain NER \cite{li2020survey,fu2021spanner}. Relation extraction (RE) is harder still: co-occurring entities are often biologically compatible without being related in the text, and a correct edge additionally depends on two correct endpoints \cite{wang-etal-2025-system-report,luan2018multi,wadden2019entity,zhong2021frustratingly}.

In the no-finetuning setting, adaptation relies on prompts, demonstrations, and model composition \cite{brown2020language,liu2023pre,rubin2022learning}. These tools create a characteristic precision--recall tension. Diverse views recover rare candidates but also produce boundary variants and unsupported edges; strict voting controls noise but discards candidates proposed by only one or two reliable views. A second unrestricted LLM pass is not a complete solution because it can rewrite correct items or introduce candidates absent from the original proposals.



\framework{} addresses this tension by separating candidate proposal from acceptance. Four retrieval-conditioned model–prompt views construct a precision-oriented backbone and a high-recall candidate union. An LLM then arbitrates indexed candidates through schema-constrained keep, drop, or local fix actions, with action-specific thresholds controlling candidate addition and deletion. After a full-graph audit, the entity set is frozen and relations are iteratively pruned to remove unsupported edges. Final fusion retains the pruned graph as a precision core and selectively recovers relations from the full-audit snapshot and a strict-consensus rerun. Recovery requires sufficient multi-view support, a fresh arbitration decision, and schema-valid endpoints in the fixed entity set, balancing relation coverage with structural consistency.

\framework{} obtains 0.4967 on the official B-board, comprising 0.7358 NER and 0.3373 RE, and exceeds the organizer baseline by 0.0487. The code is available in our
\href{https://github.com/CCL2026-Ateam/SCARF-IE}{GitHub repository}.

\section{Method}

\subsection{Problem Formulation and Overview}

Given a document $x$, the system predicts a typed graph $G=(E,R)$. An entity
$e=(s,t,y,m)$ contains a half-open character span $[s,t)$, type $y$, and
mention $m=x[s:t]$; a relation $r=(e_h,e_t,\ell)$ is a directed typed edge.
A valid prediction satisfies
\begin{equation}
m=x[s:t], \qquad r\in R \Rightarrow e_h,e_t\in E.
\label{eq:validity}
\end{equation}
The two conditions enforce textual grounding and endpoint closure.
\framework{} separates candidate coverage from commitment: multi-view
extraction first constructs a broad proposal graph, constrained arbitration
accepts or locally repairs only indexed candidates, and relation refinement
begins only after the entity set is frozen. This separation lets the proposal
stage favor recall without allowing unverified candidates to enter the final
graph directly.

\subsection{End-to-End Inference Procedure}

For each document, \framework{} retrieves demonstrations, runs four joint
entity--relation extractors, and grounds and merges their outputs. It then
arbitrates union-only entities before relations, audits the resulting graph,
and saves the finalized entity set $E^*$ and relation snapshot
$R_{\mathrm{full}}$. With $E^*$ fixed, the system iteratively prunes relations
to obtain $R_{\mathrm{iter}}$, reruns relation extraction to construct a strict
relation graph $S_R$, and recovers selected edges under schema checks,
independent arbitration, and endpoint closure. The ordering is deliberate:
entity decisions are completed before relation-only refinement, so later
relation recovery cannot introduce a new node or revive an invalid endpoint.
Table~\ref{tab:pipeline} summarizes the state transitions.

\begin{figure}[t]
  \centering
  \IfFileExists{image.png}{%
    \includegraphics[width=0.98\linewidth]{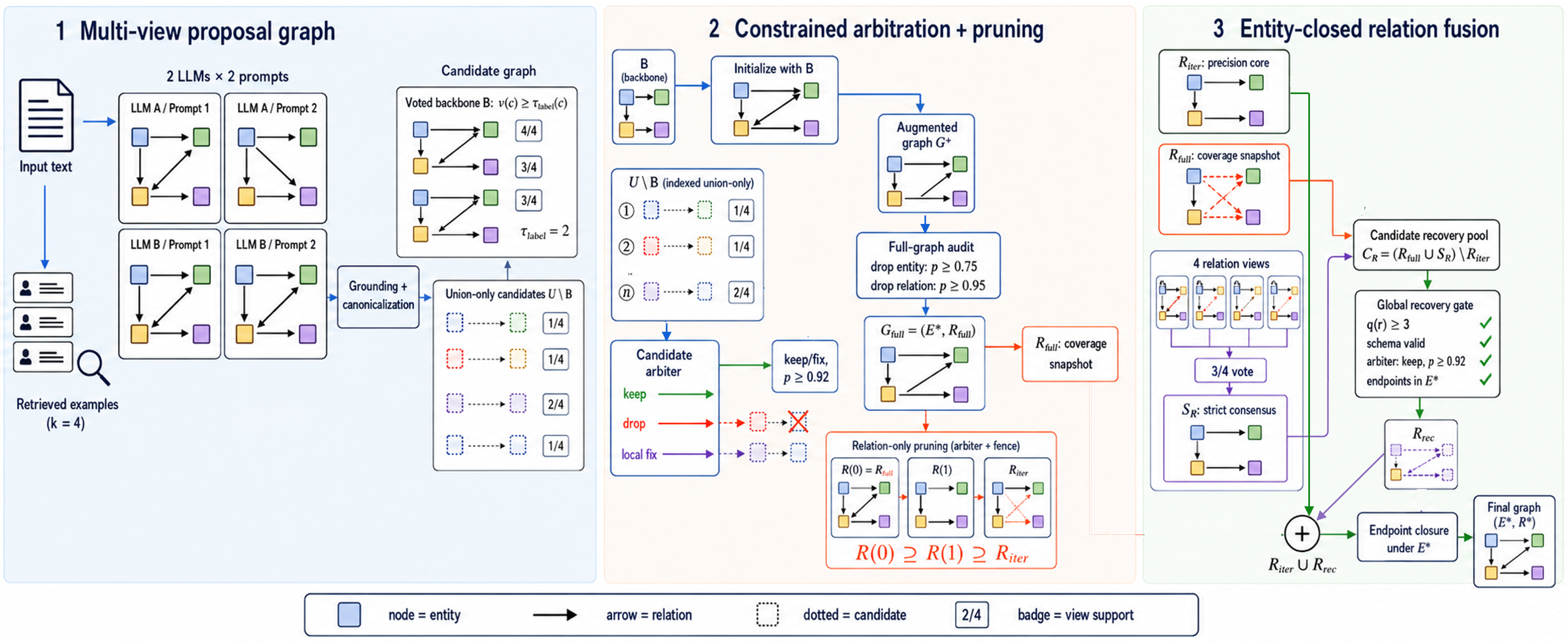}%
  }{%
    \fbox{\parbox{0.94\linewidth}{\centering
    \textbf{Overview placeholder.} Retrieval-conditioned views form a voted
    backbone and union pool; constrained arbitration adds, removes, or locally
    repairs indexed candidates; the entity set is frozen before relation
    pruning and closed fusion.}}%
  }
  \caption{Overview of \framework{}. Multi-view extraction improves candidate
  coverage, constrained arbitration controls commitment, and relation
  refinement and fusion operate over a frozen entity set.}
  \label{fig:overview}
\end{figure}

\begin{table}[t]
\centering
\caption{State transitions in \framework{}.}
\label{tab:pipeline}
\begin{tabular}{@{}llll@{}}
\toprule
Stage & Input & Output & Mutable structure \\
\midrule
Proposal & $x$, demonstrations & $B,U$ & candidates only \\
Entity arbitration & $B_E,U_E$ & $E^+$ & entities only \\
Relation augmentation & $B_R,U_R,E^+$ & $R^+$ & relations only \\
Full audit & $E^+,R^+$ & $E^*,R_{\mathrm{full}}$ & entities, then relations \\
Iterative pruning & $E^*,R_{\mathrm{full}}$ & $R_{\mathrm{iter}}$ & relations only \\
Strict rerun & $x,E^*$ & $S_R$ & relations only \\
Closed fusion & three relation graphs & $E^*,R^*$ & relations only \\
\bottomrule
\end{tabular}
\end{table}

\subsection{Retrieval-Conditioned Proposal Graph}

\paragraph{View construction.}
For each input, we retrieve $k=4$ training records by lexical overlap,
preferring relation-bearing examples when scores tie. During proxy-fold
evaluation, demonstrations are retrieved only from the training portion of
the current split. They convey label semantics, span conventions, relation
direction, and output format
\cite{lewis2020retrieval,rubin2022learning,min2022rethinking}.

We cross two LLM backends with standard and boundary-aware prompts, yielding
four proposal views under the same decoding configuration. The boundary-aware
prompt emphasizes minimal complete spans, coordination, abbreviations, and
generic-mention exclusions. Paired prompt variants use the same demonstrations
so their differences mainly reflect model and instruction variation rather
than demonstration choice. The four views are therefore complementary rather
than repeated samples of the same extractor.

Let $P_i^E(x)$ and $P_i^R(x)$ denote entity and relation proposals from view
$i\in\{1,\ldots,4\}$. Each view performs joint extraction because relation
context may disambiguate entity types and spans, but the two candidate types
are normalized separately. For every canonical candidate $c$, we record the
supporting-view set $I(c)=\{i:c\in P_i(x)\}$. This support metadata is
retained throughout the pipeline and is later reused by the backbone and
recovery gates.

\paragraph{Grounding and canonicalization.}
Generated offsets are treated as alignment hints. A grounding operator $g_x$
searches the input for the predicted surface form. A unique exact match fixes
the span; repeated occurrences are resolved by offset proximity and, when
available, incident-relation context. Candidates that cannot be aligned to a
contiguous substring are rejected.

Entities are canonicalized by $(s,t,y)$. Relation endpoints are mapped to
canonical entity identifiers and represented by
$(s_h,t_h,y_h,s_t,t_t,y_t,\ell)$. Duplicate candidates are merged, their
supporting-view sets are unioned, and relations with unresolved endpoints are
removed. Canonicalization is performed before voting so that boundary variants
and repeated strings are not counted as independent candidates.

\paragraph{Backbone and union.}
For a canonical candidate $c$, multi-view support is
\begin{equation}
v(c)=|I(c)|=\sum_{i=1}^{4}\mathbf{1}[c\in P_i(x)].
\label{eq:vote}
\end{equation}
We first define
\begin{equation}
B_E=\{e:v(e)\ge\tau^E_{\mathrm{label}(e)}\},\qquad
U_E=\{e:v(e)\ge1\},
\label{eq:entity_base_union}
\end{equation}
and, after endpoint grounding,
\begin{equation}
\begin{aligned}
B_R&=\{r:v(r)\ge\tau^R_{\mathrm{label}(r)},\ e_h(r),e_t(r)\in U_E\},\\
U_R&=\{r:v(r)\ge1,\ e_h(r),e_t(r)\in U_E\}.
\end{aligned}
\label{eq:relation_base_union}
\end{equation}
The backbone $B=(B_E,B_R)$ is precision-oriented, whereas
$U=(U_E,U_R)$ is a recall pool. The union is not merged directly; only
candidates in $U\setminus B$ are eligible for arbitration. Label-specific
thresholds are derived from training-frequency tiers and listed in
Appendix~\ref{app:thresholds}. The backbone is not assumed to be error-free;
it is only a higher-support initialization that is still exposed to the later
full-graph audit.

\subsection{Schema-Constrained Candidate Arbitration}

Voting cannot correct systematic agreement errors or recover all valid
low-support candidates. \framework{} therefore uses an LLM as a candidate-level
arbiter rather than an unrestricted second extractor. Each candidate is
serialized with a stable identifier, source text, normalized fields, support
metadata, and the current accepted graph. The arbiter returns
\begin{equation}
A(c\mid x,G)=(a_c,s_c,\widetilde c),\qquad
a_c\in\{\texttt{keep},\texttt{drop},\texttt{fix}\},
\label{eq:arbiter}
\end{equation}
where $s_c\in[0,1]$ is used only for action-specific thresholding and
$\widetilde c$ is an optional local repair. A repair may modify only the
current candidate and cannot introduce an unindexed item or regenerate the
complete graph. This restricted action space reduces the risk that the arbiter
replaces a correct extraction with an unrelated free-form prediction.

A deterministic predicate $\mathrm{Valid}_x$ checks structural validity. For
entities, it requires an exact contiguous substring, legal offsets, and a
schema label. For relations, it requires canonical endpoints, a
schema-compatible head--tail--label combination, legal direction, and no
duplicate edge. These checks handle graph well-formedness deterministically,
while the arbiter is responsible only for semantic judgment.

\paragraph{Entity-first augmentation.}
Backbone entities are initially accepted. A union-only entity is added after
a \texttt{keep} or valid \texttt{fix} decision with
$s_e\ge\gamma_{\mathrm{add}}$:
\begin{equation}
E^+=B_E\cup
\{T(e):e\in U_E\setminus B_E,\ a_e\in\{\texttt{keep},\texttt{fix}\},
\ s_e\ge\gamma_{\mathrm{add}},\ \mathrm{Valid}_x(T(e))\},
\label{eq:entity_augmentation}
\end{equation}
where $T(e)=e$ for \texttt{keep} and $T(e)=\widetilde e$ for \texttt{fix}.
Duplicate repaired entities are merged.

After $E^+$ is constructed, the relation backbone is closed over the accepted
entities:
\begin{equation}
B_R^+=\{r\in B_R:e_h(r),e_t(r)\in E^+\}.
\label{eq:closed_relation_backbone}
\end{equation}
Only union relations whose endpoints are in $E^+$ are eligible for addition:
\begin{equation}
R^+=B_R^+\cup
\{T(r):r\in U_R\setminus B_R,\ e_h(r),e_t(r)\in E^+,
\ a_r\in\{\texttt{keep},\texttt{fix}\},\ s_r\ge\gamma_{\mathrm{add}},
\ \mathrm{Valid}_x(T(r))\}.
\label{eq:relation_augmentation}
\end{equation}
This ordering prevents an unverified entity from enlarging the relation graph
and ensures that every accepted relation is closed over the current entity
set.

\paragraph{Full-graph audit.}
The augmented graph $G^+=(E^+,R^+)$ is audited in two steps. First, an entity
is removed after a \texttt{drop} decision with $s_e\ge\gamma_E^-$. A valid
entity repair is canonicalized and propagated to incident relations: endpoints
are remapped, duplicate edges merged, and ungrounded or schema-incompatible
relations discarded. Second, the remapped relation set is audited; a relation
is removed when $s_r\ge\gamma_R^-$. Relation repair is disabled in this
deletion-oriented pass. The resulting graph is
\begin{equation}
G_{\mathrm{full}}=(E^*,R_{\mathrm{full}}).
\end{equation}
From this point onward, $E^*$ is immutable. $R_{\mathrm{full}}$ is retained as
a coverage-oriented snapshot before repeated pruning. Saving this snapshot is
important because an edge removed in a later pruning round would otherwise be
absent from every recovery source.

\subsection{Entity-Invariant Relation Refinement}

Starting from $R^{(0)}=R_{\mathrm{full}}$, we repeatedly audit relations while
holding $E^*$ fixed:
\begin{align}
D^{(t)}&=\{r\in R^{(t)}:a_r=\texttt{drop},\ s_r\ge\gamma_R^-\},\\
R^{(t+1)}&=R^{(t)}\setminus D^{(t)},\qquad E^{(t+1)}=E^*.
\label{eq:iterative_prune}
\end{align}
The current relation graph is supplied as context on each pass because
removing one proximity-based or list-induced edge can clarify the remaining
candidates in the same sentence. Iteration stops when $D^{(t)}=\varnothing$
or after the maximum number of rounds. Because the
procedure only removes edges, it is monotone and leaves NER unchanged. The
resulting precision core is denoted by $R_{\mathrm{iter}}$.

\subsection{Entity-Closed Relation Fusion}

Aggressive pruning may remove difficult valid relations. We therefore combine
three relation graphs: $R_{\mathrm{full}}$, the pre-pruning snapshot;
$R_{\mathrm{iter}}\subseteq R_{\mathrm{full}}$, the precision core; and
$S_R$, a strict relation rerun over the fixed entities $E^*$. These graphs
have different roles: $R_{\mathrm{iter}}$ supplies the default precision core,
$R_{\mathrm{full}}$ preserves edges removed by repeated auditing, and $S_R$
provides an independently regenerated consensus signal.

Let $Q_i^R(x;E^*)$ denote relation proposals from strict-rerun view $i$. Their
support and strict-consensus graph are
\begin{equation}
v_S(r)=\sum_{i=1}^{4}\mathbf{1}[r\in Q_i^R(x;E^*)],\qquad
S_R=\{r:v_S(r)\ge3,\ e_h(r),e_t(r)\in E^*\}.
\label{eq:strict_consensus}
\end{equation}
The rerun contributes relations only and cannot modify $E^*$.

We define source-specific consensus and the recovery pool as
\begin{equation}
q(r)=\max\big(v(r),v_S(r)\big),\qquad
C_R=(R_{\mathrm{full}}\cup S_R)\setminus R_{\mathrm{iter}}.
\label{eq:recovery_pool}
\end{equation}
A deterministic operator $\mathcal{S}$ checks endpoint identity, head--tail
type compatibility, direction, and duplication. Each recovery candidate is
also independently re-evaluated by the relation arbiter:
\begin{equation}
R_{\mathrm{rec}}=
\{r\in C_R:q(r)\ge\tau_F,\ \mathcal{S}(r)=1,
\ a_r=\texttt{keep},\ s_r\ge\gamma_{\mathrm{add}},
\ e_h(r),e_t(r)\in E^*\}.
\label{eq:relation_recovery}
\end{equation}
Thus, an edge may be recovered through strong support in the original views,
the strict rerun, or both, but must also pass independent arbitration and
schema checks. The support condition is source-agnostic: a candidate may be
supported by the original proposal views, the strict rerun, or both.

For a relation set $R$, define endpoint closure as
\begin{equation}
\mathrm{Close}_{E^*}(R)=
\{(e_h,e_t,\ell)\in R:e_h,e_t\in E^*\}.
\label{eq:closure}
\end{equation}
The final graph is
\begin{equation}
R^*=\mathrm{Close}_{E^*}
\left(\mathcal{S}(R_{\mathrm{iter}})\cup R_{\mathrm{rec}}\right).
\label{eq:final_decoder}
\end{equation}
Fusion can therefore restore a supported relation but cannot add an entity,
change an entity boundary, or produce an orphan edge. The final closure is kept
as a defensive check even though recovery candidates have already been
validated against $E^*$.

\section{Experiments}

\subsection{Experimental Setup}

The official data consist of 1,000 labeled training records, 400 A-board records, and 600 B-board test records. We follow the official metric, where each subtask score combines F1, precision, and recall, and the final score is
\begin{equation}
  \mathrm{Total}=0.4\,\mathrm{Score}_{\mathrm{NER}}
  +0.6\,\mathrm{Score}_{\mathrm{RE}}.
\end{equation}

Our four proposal views combine two LLM backends (GPT-5.4, GPT-5.5) with standard and boundary-aware prompts. We use four retrieved demonstrations, temperature 0.7, and exact-substring entity realignment. The addition threshold is 0.92; entity and relation deletion thresholds are 0.75 and 0.95, respectively. Relation refinement runs for at most 12 rounds, and final recovery requires support from at least three views. Ablations use document-level proxy folds from the labeled training set and share the same cached proposal outputs whenever possible.

\subsection{Official Result}

\begin{table}[t]
\centering
\caption{Official B-board results. ``--'' denotes unavailable baseline subtask scores.}
\label{tab:official}
\begin{tabular}{@{}lccc@{}}
\toprule
System & Total & NER & RE \\
\midrule
Organizer baseline & 0.4480 & -- & -- \\
\framework{} & \textbf{0.4967} & 0.7358 & 0.3373 \\
\bottomrule
\end{tabular}
\end{table}

On the no-finetuning B-board, \framework{} obtains 0.4967 overall, with 0.7358 NER and 0.3373 RE, outperforming the organizer baseline by 0.0487. The considerably lower RE score indicates that relation selection remains the main bottleneck.

\subsection{Ablation Studies}

Table~\ref{tab:ablation} examines the three main decisions in \framework{}: diversified proposal views, constrained candidate arbitration, and entity-closed relation refinement.

\begin{table}[t]
\centering
\caption{Ablation results on labeled proxy folds.}
\label{tab:ablation}
\begin{tabular}{@{}lccc@{}}
\toprule
Configuration & Total & NER & RE \\
\midrule
Single view & 0.4312 & 0.6425 & 0.2903 \\
Repeated same view ($4$ calls) & 0.4536 & 0.6760 & 0.3053 \\
Four diverse views, backbone & 0.4718 & 0.7094 & 0.3134 \\
\midrule
Direct union & 0.4624 & 0.6880 & 0.3120 \\
$+$ indexed arbitration & 0.4809 & 0.7228 & 0.3196 \\
\midrule
$+$ full-graph audit & 0.4884 & 0.7354 & 0.3238 \\
$+$ iterative pruning & 0.4917 & 0.7354 & 0.3293 \\
Fusion without $R_{\mathrm{full}}$ & 0.4922 & 0.7354 & 0.3301 \\
Fusion without $S_R$ & 0.4931 & 0.7354 & 0.3315 \\
Complete decoder & \textbf{0.4960} & \textbf{0.7354} & \textbf{0.3364} \\
\bottomrule
\end{tabular}
\end{table}

\paragraph{Effect of multi-view proposals.}
Repeating the same view four times improves Total from 0.4312 to 0.4536, showing that repeated inference provides some stability. Replacing these repeated calls with two model backends and two prompt variants further raises Total to 0.4718. The gain is dominated by NER, which increases from 0.6760 to 0.7094, while RE improves from 0.3053 to 0.3134. This comparison uses the same proposal-call budget and therefore attributes the additional gain to complementary model and boundary views rather than to the number of calls alone.

\paragraph{Effect of constrained arbitration.}
Directly merging the union reduces Total from the voted-backbone result of 0.4718 to 0.4624, confirming that broader coverage also introduces substantial noise. Indexed arbitration instead raises Total to 0.4809, improving both NER and RE. Compared with unrestricted merging, the constrained \texttt{keep}/\texttt{drop}/\texttt{fix} action space prevents low-support candidates from entering the graph without verification. The full-graph audit provides a further 0.0075 Total gain, primarily through better entity precision and boundary correction.

\paragraph{Effect of relation refinement and fusion.}
Iterative relation pruning improves RE from 0.3238 to 0.3293 while leaving NER unchanged at 0.7354, which is consistent with the entity-invariant design. The complete decoder reaches 0.4960 Total and 0.3364 RE. Removing $R_{\mathrm{full}}$ lowers Total by 0.0038, whereas removing $S_R$ lowers it by 0.0029, indicating that both recovery sources are useful and complementary. The larger degradation without $R_{\mathrm{full}}$ suggests that the full-audit snapshot recovers more valid edges removed during repeated pruning, while $S_R$ supplies an independent consensus signal.

\section{Conclusion}

We presented \framework{}, a training-free framework that separates broad candidate proposal from conservative graph commitment. Retrieval-conditioned views build a voted backbone and union pool; constrained arbitration performs only indexed local decisions; relation-only refinement preserves a frozen entity set; and entity-closed fusion recovers edges without reopening entity extraction. On the official CCL2026-MGBIE test set, \framework{} reaches 0.4967 overall, with 0.7358 NER and 0.3373 RE. The remaining entity--relation gap suggests that future gains should come from better evidence calibration for implicit, long-distance, and rare relations rather than unconstrained pair generation.

\section*{Acknowledgments}
We thank the CCL organizing committee for organizing the shared task and providing the datasets and evaluation platform.

\clearpage
\bibliographystyle{ccl}
\bibliography{ref}

@inproceedings{wang-etal-2025-system-report,
  title = {System Report for {CCL}25-Eval Task 10: {SRAG}-{MAV} for Fine-Grained {C}hinese Hate Speech Recognition},
  author = {Wang, Jiahao and Liu, Ramen and Zhang, Longhui and Li, Jing},
  editor = {Lin, Hongfei and Li, Bin and Tan, Hongye},
  booktitle = {Proceedings of the 24th {C}hina National Conference on Computational Linguistics ({CCL} 2025)},
  month = aug,
  year = {2025},
  address = {Jinan, China},
  publisher = {Chinese Information Processing Society of China},
  url = {https://aclanthology.org/2025.ccl-2.47/},
  pages = {395--402}
}

@inproceedings{brown2020language,
  title = {Language Models are Few-Shot Learners},
  author = {Brown, Tom B. and Mann, Benjamin and Ryder, Nick and Subbiah, Melanie and Kaplan, Jared and Dhariwal, Prafulla and Neelakantan, Arvind and Shyam, Pranav and Sastry, Girish and Askell, Amanda and others},
  booktitle = {Advances in Neural Information Processing Systems},
  volume = {33},
  pages = {1877--1901},
  year = {2020}
}

@inproceedings{lewis2020retrieval,
  title = {Retrieval-Augmented Generation for Knowledge-Intensive {NLP} Tasks},
  author = {Lewis, Patrick and Perez, Ethan and Piktus, Aleksandra and Petroni, Fabio and Karpukhin, Vladimir and Goyal, Naman and Kuttler, Heinrich and Lewis, Mike and Yih, Wen-tau and Rockt{\"a}schel, Tim and Riedel, Sebastian and Kiela, Douwe},
  booktitle = {Advances in Neural Information Processing Systems},
  volume = {33},
  pages = {9459--9474},
  year = {2020}
}

@article{liu2023pre,
  title={Pre-train, prompt, and predict: A systematic survey of prompting methods in natural language processing},
  author={Liu, Pengfei and Yuan, Weizhe and Fu, Jinlan and Jiang, Zhengbao and Hayashi, Hiroaki and Neubig, Graham},
  journal={ACM computing surveys},
  volume={55},
  number={9},
  pages={1--35},
  year={2023},
  publisher={ACM New York, NY}
}

@inproceedings{min2022rethinking,
  title={Rethinking the Role of Demonstrations: What Makes In-Context Learning Work?},
  author={Min, Sewon and Lyu, Xinxi and Holtzman, Ari and Artetxe, Mikel and Lewis, Mike and Hajishirzi, Hannaneh and Zettlemoyer, Luke},
  booktitle={Proceedings of the 2022 Conference on Empirical Methods in Natural Language Processing},
  pages={11048--11064},
  year={2022},
  address={Abu Dhabi, United Arab Emirates},
  publisher={Association for Computational Linguistics},
  doi={10.18653/v1/2022.emnlp-main.759},
  url={https://aclanthology.org/2022.emnlp-main.759/}
}

@inproceedings{rubin2022learning,
  title={Learning to retrieve prompts for in-context learning},
  author={Rubin, Ohad and Herzig, Jonathan and Berant, Jonathan},
  booktitle={Proceedings of the 2022 conference of the North American chapter of the association for computational linguistics: human language technologies},
  pages={2655--2671},
  year={2022}
}

@article{li2020survey,
  title={A survey on deep learning for named entity recognition},
  author={Li, Jing and Sun, Aixin and Han, Jianglei and Li, Chenliang},
  journal={IEEE transactions on knowledge and data engineering},
  volume={34},
  number={1},
  pages={50--70},
  year={2020},
  publisher={IEEE}
}

@inproceedings{fu2021spanner,
  title={SpanNER: Named entity re-/recognition as span prediction},
  author={Fu, Jinlan and Huang, Xuan-Jing and Liu, Pengfei},
  booktitle={Proceedings of the 59th Annual Meeting of the Association for Computational Linguistics and the 11th International Joint Conference on Natural Language Processing (Volume 1: Long Papers)},
  pages={7183--7195},
  year={2021}
}

@inproceedings{luan2018multi,
  title={Multi-task identification of entities, relations, and coreference for scientific knowledge graph construction},
  author={Luan, Yi and He, Luheng and Ostendorf, Mari and Hajishirzi, Hannaneh},
  booktitle={Proceedings of the 2018 conference on empirical methods in natural language processing},
  pages={3219--3232},
  year={2018}
}

@inproceedings{wadden2019entity,
  title={Entity, relation, and event extraction with contextualized span representations},
  author={Wadden, David and Wennberg, Ulme and Luan, Yi and Hajishirzi, Hannaneh},
  booktitle={Proceedings of the 2019 conference on empirical methods in natural language processing and the 9th international joint conference on natural language processing (emnlp-ijcnlp)},
  pages={5784--5789},
  year={2019}
}

@inproceedings{zhong2021frustratingly,
  title={A frustratingly easy approach for entity and relation extraction},
  author={Zhong, Zexuan and Chen, Danqi},
  booktitle={Proceedings of the 2021 conference of the North American chapter of the association for computational linguistics: human language technologies},
  pages={50--61},
  year={2021}
}
\newpage
\appendix

\section{Prompts and Implementation Details}
\label{app:prompts}

This appendix lists the complete prompt templates used by \framework{}. The placeholders such as \texttt{\{text\}}, \texttt{\{examples\}}, \texttt{\{entities\}}, and \texttt{\{candidates\}} are filled at runtime. The schema sanity operator and endpoint-closure checks in the fusion stage are deterministic and do not use an LLM prompt.

\subsection{Proposal Quorums and Decision Bands}
\label{app:thresholds}

Table~\ref{tab:all_thresholds} gives the four-view backbone quorums instantiated from training-frequency ranks. These thresholds determine which candidates enter the proposal backbone; they are not used by the final label-agnostic recovery gate.

\begin{table}[h]
\centering
\caption{Proposal support thresholds over four views.}
\label{tab:all_thresholds}
\begin{tabular}{@{}lclc@{}}
\toprule
Entity & $\tau_E$ & Relation & $\tau_R$ \\
\midrule
\texttt{ABS} & 2 & \texttt{AFF} & 3 \\
\texttt{BIS} & 2 & \texttt{CON} & 1 \\
\texttt{BM} & 3 & \texttt{HAS} & 3 \\
\texttt{CHR} & 2 & \texttt{LOI} & 2 \\
\texttt{CROP} & 2 & \texttt{OCI} & 2 \\
\texttt{CROSS} & 4 & \texttt{USE} & 4 \\
\texttt{GENE} & 3 & & \\
\texttt{GST} & 2 & & \\
\texttt{MRK} & 4 & & \\
\texttt{QTL} & 2 & & \\
\texttt{TRT} & 3 & & \\
\texttt{VAR} & 3 & & \\
\bottomrule
\end{tabular}
\end{table}

Union additions use $\gamma_{\mathrm{add}}=0.92$. Deletion thresholds are $\gamma_E^-=0.75$ for entities and $\gamma_R^-=0.95$ for relations. Fixed-entity relation recovery uses $\tau_F=3$ for every relation label and reuses $\gamma_{\mathrm{add}}$. The system runs at most 12 relation-only pruning passes and stops earlier at a fixed point.

\subsection{Joint Entity and Relation Extraction Prompt}

\begin{promptbox}{System message for joint extraction}
You are an expert information-extraction system for cereal/millet breeding literature (foxtail millet, sorghum, oat, buckwheat, barley, broomcorn millet, various food legumes, etc.). You extract named entities and the semantic relations between them, strictly grounded in the given English text.
\end{promptbox}

\begin{promptbox}{User prompt for joint extraction}
ENTITY TYPES (12). Extract spans EXACTLY as they appear in the text (do not translate, normalize, expand abbreviations, or merge):
- CROP : crop species / class / genus. e.g. sorghum, foxtail millet, Tartary buckwheat, Setaria italica, oat, barley
- VAR  : a specific cultivar / variety / accession / line / genotype / mutant / transgenic material / germplasm name or code. e.g. Jingu 21, An04-4783, LN-sensitive genotype, near-isogenic lines, transgenic lines, diploid sorghum inbreds
- TRT  : a phenotypic / agronomic / quality / resistance / physiological trait or measured indicator. e.g. plant height, seed yield, kernel weight, drought tolerance, chlorophyll content, milling traits
- GST  : a growth / developmental / measurement stage. e.g. seedling stage, maturity, grain-filling stage, heading stage
- GENE : a gene, candidate gene, gene-family member, gene symbol. e.g. Waxy, Dw6, SiCST1, SbSNAC1, FtMYB10
- QTL  : a QTL, locus, mapping interval, MQTL, resistance locus. e.g. qPH3.1, drought tolerance QTL, QTL for SDW, 6H QTL
- MRK  : a molecular marker (SSR/SNP/InDel/KASP/DArT...). e.g. GBM1498, KASP_Chr2_15Mb, SB3344
- CHR  : a chromosome / linkage group / chromosome segment. e.g. Chr1, chromosome 2, chromosome 2H, LG10, SBI-03, 6H
- BM   : a breeding / screening / detection / omics / mapping method or technique. e.g. hybridization, QTL mapping, RNA-Seq, GWAS, positional cloning, marker-assisted selection
- CROSS: a parent/cross combination expression. e.g. A x B, Prisma x Apex, Yugu 5 x Jigu 31
- ABS  : an abiotic stress / treatment / non-living adverse condition. e.g. drought stress, salt stress, heat stress, low nitrogen (LN), PEG treatment
- BIS  : a biotic stress / pest / pathogen / disease. e.g. stem rust, aphids, southern root-knot nematodes (RKN), stalk rot

RELATION TYPES (6 coarse classes). A relation is directional head -> tail. Only extract a relation when the text gives DIRECT evidence (a verb/phrase linking the two); do NOT infer from mere co-occurrence:
- CON (contains / belongs-to / is-a / alias / abbreviation / synonym / apposition). Typical: CROP->VAR (a variety belongs to a crop), GENE<->GENE alias, full name<->abbreviation, scientific<->common name. e.g. "barley cultivar 'Tadmor'" => barley CON Tadmor
- USE (uses / employs / applies / via / by / through a method/technique/material). Typical: VAR->BM, BM->GENE/QTL/MRK, applied-via. e.g. "identified via positional cloning" => positional cloning USE <target>
- HAS (an object has / shows / exhibits / possesses a trait). Typical: VAR->TRT, CROP->TRT. Triggers: showed, had, exhibited, possesses, is tolerant/resistant, higher/lower <trait>. e.g. "sorghum inbreds have higher kernel weight" => inbreds HAS kernel weight
- AFF (affects / regulates / promotes / suppresses / induces / responds / sensitive / tolerant / resistant; a directional effect). Typical: ABS->TRT, GENE->TRT, BIS->TRT, ABS->GENE, QTL->TRT. Triggers: affect, regulate, enhance, improve, reduce, increase, decrease, inhibit, induce, responsive to, sensitive to, tolerant to, resistant to, damaged by, infected by. e.g. "LN improved root growth" => LN AFF root growth
- OCI (occurs-in / measured-at / investigated-at / treated-at a growth stage). Typical: TRT->GST, ABS->GST, BIS->GST. e.g. "kernel weight measured at maturity" => kernel weight OCI maturity
- LOI (located / mapped / linked / associated / candidate / co-localized; molecular-evidence positioning). Typical: QTL->CHR, QTL->TRT, MRK->QTL, GENE->CHR, MRK->CHR, GENE->TRT. Triggers: located on, mapped to, linked to, associated with, flanked by, candidate for, co-localized with, on chromosome. e.g. "QTL on chromosome 2" => QTL LOI chromosome 2

OUTPUT FORMAT - output ONLY a single JSON object, no markdown, no commentary:
{
  "entities": [{"start": <int>, "end": <int>, "text": "<exact span>", "label": "<TYPE>"}],
  "relations": [{"head": "<exact span>", "head_type": "<TYPE>", "tail": "<exact span>", "tail_type": "<TYPE>", "label": "<REL>"}]
}
RULES:
1. "text" / "head" / "tail" MUST be copied character-for-character from the input text (a contiguous substring). Do not paraphrase.
2. start/end are character offsets; if unsure, give your best estimate. They will be re-aligned automatically, so prioritize EXACT span text over exact offsets.
3. Every head/tail in relations MUST also appear as an entity (same text & type).
4. If a span appears multiple times, you may extract the most relevant occurrence; offsets need not be perfect.
5. Extract relations aggressively where evidence exists. Relations are weighted heavily. But never fabricate relations without textual support.
6. If no entities/relations, output empty arrays.

SPAN-BOUNDARY CONVENTIONS (enabled for the convention prompt variant):
- Extract the MINIMAL but COMPLETE term. Drop leading descriptive/quantitative modifiers that are not part of the term name: "abnormal X"->"X", "increased/reduced/higher/lower X content"->"X content" only if the change-word is not intrinsic; "major QTL"/"minor QTL"->"QTL", "14 QTL hotspot regions"->"QTL hotspot regions", "domesticated chickpea"->"chickpea", "400 mM salinity"->"salinity".
- Keep an entity together with its parenthetical abbreviation as ONE span when written as "full name (ABBR)": e.g. "spike length (SL)" is a single TRT span (do NOT also emit "SL" and "spike length" separately). When only the abbreviation appears alone elsewhere, that standalone occurrence is its own span.
- Do NOT merge two coordinated items into one span: "chromosomes 3 and 7" -> annotate "chromosomes 3" (and "7"/"chromosome 7" if it is a real chromosome mention), not the whole coordinated phrase. "qPH7.1/qBX7.1" are two separate QTLs.
- A leading category word can be part of the name in this domain: "Gene Si1g06530", "QTL QSc/Sl.cib-7H". When the text writes the type word immediately before the identifier, include it.
- Be conservative with generic/abstract mentions: only extract a term as an entity when it denotes a concrete object in context. Plural generic mentions (e.g. "markers", "traits", "genes") are usually NOT annotated unless they are the specific subject; specific plurals like "QTLs", "SNPs" may be annotated when they are the focus.
- Precision matters as much as recall (scoring weights F1 0.5 + P 0.25 + R 0.25). Prefer not to emit a span you are unsure about.

=== EXAMPLES ===
TEXT:
{example_text_1}
OUTPUT:
{example_output_1}

...

=== NOW EXTRACT FROM THIS TEXT ===
TEXT:
{text}
OUTPUT:
\end{promptbox}

\subsection{Fixed-Entity Relation Extraction Prompt}

\begin{promptbox}{System message for fixed-entity relation extraction}
You are an expert relation-extraction system for cereal/millet breeding literature. Given a text and a fixed list of entities, you extract the directional semantic relations that hold between those entities, strictly grounded in the text.
\end{promptbox}

\begin{promptbox}{User prompt for fixed-entity relation extraction}
RELATION TYPES (6 coarse classes). A relation is directional head -> tail. Only extract a relation when the text gives DIRECT evidence (a verb/phrase linking the two); do NOT infer from mere co-occurrence:
- CON (contains / belongs-to / is-a / alias / abbreviation / synonym / apposition). Typical: CROP->VAR (a variety belongs to a crop), GENE<->GENE alias, full name<->abbreviation, scientific<->common name. e.g. "barley cultivar 'Tadmor'" => barley CON Tadmor
- USE (uses / employs / applies / via / by / through a method/technique/material). Typical: VAR->BM, BM->GENE/QTL/MRK, applied-via. e.g. "identified via positional cloning" => positional cloning USE <target>
- HAS (an object has / shows / exhibits / possesses a trait). Typical: VAR->TRT, CROP->TRT. Triggers: showed, had, exhibited, possesses, is tolerant/resistant, higher/lower <trait>. e.g. "sorghum inbreds have higher kernel weight" => inbreds HAS kernel weight
- AFF (affects / regulates / promotes / suppresses / induces / responds / sensitive / tolerant / resistant; a directional effect). Typical: ABS->TRT, GENE->TRT, BIS->TRT, ABS->GENE, QTL->TRT. Triggers: affect, regulate, enhance, improve, reduce, increase, decrease, inhibit, induce, responsive to, sensitive to, tolerant to, resistant to, damaged by, infected by. e.g. "LN improved root growth" => LN AFF root growth
- OCI (occurs-in / measured-at / investigated-at / treated-at a growth stage). Typical: TRT->GST, ABS->GST, BIS->GST. e.g. "kernel weight measured at maturity" => kernel weight OCI maturity
- LOI (located / mapped / linked / associated / candidate / co-localized; molecular-evidence positioning). Typical: QTL->CHR, QTL->TRT, MRK->QTL, GENE->CHR, MRK->CHR, GENE->TRT. Triggers: located on, mapped to, linked to, associated with, flanked by, candidate for, co-localized with, on chromosome. e.g. "QTL on chromosome 2" => QTL LOI chromosome 2

OUTPUT FORMAT - output ONLY a JSON object:
{"relations": [{"head_id": <int>, "tail_id": <int>, "label": "<REL>"}]}
RULES:
1. head_id / tail_id refer to the "id" field of the provided entities.
2. label is one of: CON, USE, HAS, AFF, OCI, LOI.
3. Only output a relation when the text gives DIRECT evidence linking the two entities (a verb/phrase). Do NOT infer from mere co-occurrence.
4. Relations are directional (head -> tail). Choose the correct direction per the type definitions.
5. The same entity pair may have at most one relation label unless the text clearly supports more. Output an empty array if there are no well-supported relations.
6. Relations are weighted heavily in scoring. Extract every well-supported relation, but do not fabricate.

=== EXAMPLES ===
TEXT:
{example_text_1}
ENTITIES:
{example_entity_list_1}
OUTPUT:
{example_relation_output_1}

...

=== NOW EXTRACT RELATIONS ===
TEXT:
{text}
ENTITIES:
[
  {"id": 0, "text": "{entity_text_0}", "type": "{entity_type_0}"},
  {"id": 1, "text": "{entity_text_1}", "type": "{entity_type_1}"}
]
OUTPUT:
\end{promptbox}

\subsection{Entity Candidate Audit Prompt}

\begin{promptbox}{System message for entity candidate audit}
You are a strict information-extraction auditor for cereal/millet breeding literature. You judge whether candidate entities should be added to an existing high-precision extraction. Return strict JSON only.
\end{promptbox}

\begin{promptbox}{User prompt for entity candidate audit}
Entity labels:
- CROP crop species/class/genus
- VAR cultivar/variety/accession/line/genotype/mutant/transgenic material/germplasm
- TRT phenotypic/agronomic/quality/resistance/physiological trait or measured indicator
- GST growth/developmental/measurement stage
- GENE gene/candidate gene/gene-family member/gene symbol
- QTL QTL/locus/mapping interval/MQTL/resistance locus
- MRK molecular marker
- CHR chromosome/linkage group/chromosome segment
- BM breeding/screening/detection/omics/mapping method
- CROSS parent/cross combination
- ABS abiotic stress/treatment/non-living adverse condition
- BIS biotic stress/pest/pathogen/disease

Audit rules:
1. Judge each ADD_CANDIDATE independently against TEXT.
2. Keep only if the candidate span is a contiguous substring and the label matches the local meaning.
3. Existing strict entities are already accepted; use them only as context, not as a reason to reject a valid missing entity.
4. Drop generic words, unsupported spans, duplicate/overlapping variants that do not improve extraction, or labels inferred only from topic.
5. If the entity is real but span or label is slightly wrong, action="fix" and provide corrected.
6. Prefer precision over recall. A weak candidate should be dropped.
TEXT:
{text}

EXISTING_STRICT_ENTITIES:
{existing_strict_entities_json}

VALIDATION_GOLD_LABEL_EXAMPLES:
{label_examples_json}
Use these as label semantics examples only. They are not candidates for the current TEXT.

ADD_CANDIDATES:
{add_candidates_json}

Return this JSON shape:
{
  "decisions": [
    {
      "id": "<candidate id>",
      "action": "keep|drop|fix",
      "confidence": 0.0,
      "reason": "short reason",
      "corrected": null
    }
  ]
}

For fixed entities, corrected must be {"text": "...", "label": "...", "start": <int|null>, "end": <int|null>}.
\end{promptbox}

\subsection{Relation Candidate Audit Prompt}

\begin{promptbox}{System message for relation candidate audit}
You are a strict information-extraction auditor for cereal/millet breeding literature. You judge whether candidate relations should be added to an existing high-precision extraction. Return strict JSON only.
\end{promptbox}

\begin{promptbox}{User prompt for relation candidate audit}
Relation labels:
- CON contains/belongs-to/is-a/alias/abbreviation/synonym/apposition
- USE uses/employs/applies/via/by/through method/technique/material
- HAS object has/shows/exhibits/possesses a trait
- AFF affects/regulates/promotes/suppresses/induces/responds/sensitive/tolerant/resistant
- OCI occurs-in/measured-at/investigated-at/treated-at a growth stage
- LOI located/mapped/linked/associated/candidate/co-localized molecular positioning

Audit rules:
1. Judge each ADD_RELATION_CANDIDATE independently against TEXT.
2. Keep only if the relation has direct textual evidence and the label direction is correct.
3. Drop relations supported only by co-occurrence, broad topic, or biological plausibility.
4. Endpoints are already accepted entities; do not reject just because an endpoint is newly added.
5. If a candidate is real but label/direction/endpoints are slightly wrong, action="fix" only when the corrected relation can be formed from BASE_ENTITIES.
6. Prefer precision over recall. A weak candidate should be dropped.
TEXT:
{text}

BASE_ENTITIES:
{base_entities_json}

EXISTING_BASE_RELATIONS:
{existing_base_relations_json}

VALIDATION_GOLD_RELATION_EXAMPLES:
{relation_examples_json}
Use these as label semantics examples only. They are not candidates for the current TEXT.

ADD_RELATION_CANDIDATES:
{add_relation_candidates_json}

Return this JSON shape:
{
  "decisions": [
    {
      "id": "<candidate id>",
      "action": "keep|drop|fix",
      "confidence": 0.0,
      "reason": "short reason",
      "corrected": null
    }
  ]
}

For fixed relations, corrected must be {"head": "...", "head_type": "...", "tail": "...", "tail_type": "...", "label": "..."}.
\end{promptbox}

\subsection{Item-level Output Audit Prompt}

\begin{promptbox}{System message for item-level output audit}
You are a strict information-extraction auditor for cereal/millet breeding literature. You judge existing entity and relation candidates only. Return strict JSON only.
\end{promptbox}

\begin{promptbox}{User prompt for item-level output audit and pruning}
Entity labels:
- CROP crop species/class/genus
- VAR cultivar/variety/accession/line/genotype/mutant/transgenic material/germplasm
- TRT phenotypic/agronomic/quality/resistance/physiological trait or measured indicator
- GST growth/developmental/measurement stage
- GENE gene/candidate gene/gene-family member/gene symbol
- QTL QTL/locus/mapping interval/MQTL/resistance locus
- MRK molecular marker
- CHR chromosome/linkage group/chromosome segment
- BM breeding/screening/detection/omics/mapping method
- CROSS parent/cross combination
- ABS abiotic stress/treatment/non-living adverse condition
- BIS biotic stress/pest/pathogen/disease

Relation labels:
- CON contains/belongs-to/is-a/alias/abbreviation/synonym/apposition
- USE uses/employs/applies/via/by/through method/technique/material
- HAS object has/shows/exhibits/possesses a trait
- AFF affects/regulates/promotes/suppresses/induces/responds/sensitive/tolerant/resistant
- OCI occurs-in/measured-at/investigated-at/treated-at a growth stage
- LOI located/mapped/linked/associated/candidate/co-localized molecular positioning

Audit rules:
1. Judge each candidate independently against the current TEXT.
2. Entity text must be a contiguous substring and label must match the meaning.
3. Relation must have direct textual evidence; do not infer from co-occurrence.
4. Relation head/tail must be grounded in the text and label direction must be correct.
5. If a candidate is nearly correct but label/span/relation label is wrong, action="fix" and provide corrected.
6. If unsupported, generic, hallucinated, or only weakly implied, action="drop".
TEXT:
{text}

CANDIDATES:
{candidates_json}

Return this JSON shape:
{
  "decisions": [
    {
      "id": "E0",
      "kind": "entity",
      "action": "keep|drop|fix",
      "confidence": 0.0,
      "reason": "short reason",
      "corrected": null
    }
  ]
}

For fixed entities, corrected must be {"text": "...", "label": "...", "start": <int|null>, "end": <int|null>}.
For fixed relations, corrected must be {"head": "...", "head_type": "...", "tail": "...", "tail_type": "...", "label": "..."}.
\end{promptbox}

\end{document}